\documentclass{article} 
\usepackage{iclr2027_conference,times}

\usepackage{amsmath,amsfonts,bm}

\def\eqref#1{equation~\ref{#1}}

\def\1{\bm{1}}

\DeclareMathAlphabet{\mathsfit}{\encodingdefault}{\sfdefault}{m}{sl}
\SetMathAlphabet{\mathsfit}{bold}{\encodingdefault}{\sfdefault}{bx}{n}

\usepackage{hyperref}
\usepackage{url}
\usepackage{pifont}

\usepackage{amsmath,amssymb,booktabs,graphicx}
\usepackage{wrapfig}

\usepackage{xcolor}

\newcommand{\ci}[1]{$^{\pm#1}$}

\title{RePT: Re-targeted Post-Training for Multi-Agent Traffic Simulation}

\author{Seong-Eun Hong$^{1}$, JuYeong Hwang$^{1}$, JaeYong Park$^{1}$, Jinhyun Kim$^{1}$, \\
\textbf{Jeongyoun Kwon$^{1}$, Jinkyu Kim$^{2}$, Seokha Moon$^{2}$, Ri Yu$^{3}$, HyeongYeop Kang$^{1,}$\thanks{Corresponding author.}} \\
$^{1}$Korea University \quad $^{2}$Kakao Mobility \quad $^{3}$Ajou University \\
\texttt{seong\_eun@korea.ac.kr, siamiz\_hkang@korea.ac.kr}
}

\iclrfinalcopy
\begin{document}

\maketitle

\begin{abstract}
Traffic agents for closed-loop evaluation are trained by imitating logged driving, and reinforcement learning post-training is meant to repair the interactions imitation gets wrong: the merges and unprotected turns where a driver could yield or push ahead, but the log shows only what one driver did.
We show that current post-training does not fix these scenes, and trace the reason to where its reward is placed. Existing methods reward each rollout for resembling recorded driving and apply that reward across the whole training set. Most of the gradient therefore goes to scenes the model already drives well. On the difficult scenes every rollout fails, so rewards are nearly equal, the update is weak, and the little signal left simply reinforces the least bad failure. RePT (Re-targeted Post-Training) makes two changes. It post-trains only on the scenes the supervised model scores lowest, chosen once before training. And because these scenes collapse onto one failing behavior before any alternative can succeed, it adds a diversity bonus: rollouts are clustered by their joint trajectories, since what must stay distinct is whether an agent yields or pushes ahead, each is rewarded for standing outside the others' clusters, and none is rewarded once its realism falls a margin below the group mean. Alternatives thus keep being sampled until the realism reward can tell which one clears the interaction. On WOSAC 2025, RePT sets the highest realism reported and is the only post-training we test, ours or published, that improves the hardest scenes at all, with no change to architecture or inference cost.
\end{abstract}

\section{Introduction}
Whether a self-driving car gets into a dense lane of traffic is not up to the car alone; it depends on whether the driver behind the gap lets it in. Testing such a car therefore needs other drivers who respond to it; this is closed-loop simulation, and its drivers are themselves learned models that drive one short motion token at a time, trained to copy recorded human driving. Most of driving is routine, and copying handles it well. The trouble is the moments the test is for, where the recorded drivers themselves did not all do the same thing: in one merge the driver yields, in the next an equally reasonable driver holds the gap. A model trained to match both on average slows down, speeds up, and commits to neither, and the car under test ends up facing a driver that does not exist on the road. Reinforcement learning post-training was introduced to repair these scenes, and it does raise the benchmark score. But when we ask where the improvement comes from, it comes from the scenes that were already fine; the difficult scenes, the reason post-training exists, are left where imitation left them.

We now explain why. Existing methods draw scenes from the full training set, let the model drive each scene several times, and score every such rollout for realism, that is, for how closely it resembles recorded driving.
Each rollout is then compared with a baseline set by the model's own driving: in some methods the score the supervised model earned on that scene, in others the average score of the other rollouts for the same scene. This baseline behaves differently on the two kinds of scene. On a scene the model already drives well, its rollouts are all plausible and differ in small ways, and those small differences decide which ones exceed the baseline, so every such scene delivers a clear and consistent learning signal. On a scene the model drives badly, the rollouts start out varied, since the scene admits several resolutions and the supervised model has committed to none. 
Neither way of scoring them picks out the one worth keeping. Measured against a fixed threshold they all fall short and are pushed down together. Measured against each other, the rollouts score almost the same because all of them fail, so the update is small, and it favors whichever failed least. That rollout gets reinforced; the others get nothing for having tried something different. After a few updates the policy produces only the reinforced behavior, and the alternatives are no longer sampled, so if one of them was a viable behavior, the policy will never find out.

The same problem is known in reinforcement learning (RL) for language models. There, RL with verifiable rewards has been shown to sharpen the base model's distribution rather than extend it~\citep{yue2025does}, and group relative policy optimization (GRPO)~\citep{shao2024deepseekmath} gives no gradient on prompts where every rollout receives the same reward~\citep{yu2025dapo}. Two remedies have been proposed. One skips the prompts that carry no signal and chooses the rest by difficulty~\citep{NEURIPS2025_45d58239}; the other protects or rewards diversity, through entropy bonuses~\citep{cui2025entropy} or by rewarding a rollout for differing from the other rollouts in its group~\citep{li2025jointly}.

Neither remedy can be used in traffic simulation as it is, for several reasons. First, skipping is not an option. Skipping prompts that carry no signal costs a language model little, because the verifier catches a wrong answer and a hard problem can wait; in traffic simulation the groups that give no gradient are the difficult scenes themselves, so skipping them means giving up on them. Second, traffic simulation has no verifier. Realism is a continuous score, not a right-or-wrong verdict, so a rollout that stands out by leaving the road still counts as different and would be rewarded for it. Third, tokens are the wrong place to measure difference. Neighboring tokens are nearly the same movement, and two different token strings can be the same maneuver, such as yielding a moment earlier or later. What must be kept apart is whether the agents yielded or pushed through, and that shows only in their joint trajectories. Fourth, a simulator cannot afford to sharpen at all. It is scored on the spread of its rollouts, not on any single one, and a planner tested against it has to meet every driver the road contains, not the average one. In addition, because we ask where the gain comes from, the scenes that receive the reward must be fixed before training; re-choosing them as the policy improves would mix a curriculum effect into the answer. What is needed is therefore a learning signal inside the difficult scenes themselves: rollouts that stay apart in trajectory space and are rewarded only while each remains a plausible way to drive.

RePT (Re-targeted Post-Training) follows from this. It post-trains only on the scenes the supervised model scores lowest, chosen once and never re-selected. Within each scene it draws $K$ rollouts, clusters them in trajectory space, and rewards each rollout more when fewer of the other rollouts share its cluster. A rollout whose realism falls a margin below the group mean receives no diversity bonus, so diversity is rewarded only among plausible ways to drive. Architecture and inference cost are unchanged. We show three things. 
(i) Full-set post-training of a state-of-the-art tokenized traffic model concentrates its gradient on the scenes the supervised model already handles and leaves the hardest quartile unimproved. This holds for threshold-based, group-relative, and adversarial objectives alike.
(ii) The failure on difficult scenes is a diversity failure: without the diversity bonus the rollouts narrow, visible as a drop in the kinematic score, and aiming the reward at them does not by itself recover them.
(iii) A realism-gated diversity bonus in trajectory space preserves the signal exactly there; with targeting, it lifts the hardest quartile above the supervised model and reaches the best realism reported on the Waymo Open Sim Agents Challenge (WOSAC) test split~\citep{montali2023waymo}.

\section{Related Work}
\paragraph{Tokenized traffic simulation.}
Casting multi-agent motion as next-token prediction was introduced by MotionLM~\citep{seff2023motionlm} and Trajeglish~\citep{philion2024trajeglish}, which discretize trajectories into a vocabulary of short motion segments and generate the joint future of all agents autoregressively. 
SMART~\citep{wu2024smart} scaled the formulation and won the 2024 WOSAC~\citep{montali2023waymo} on the Waymo Open Motion Dataset (WOMD)~\citep{ettinger2021large}. WOSAC has since been the standard evaluation for this line of work, and SMART its common backbone.
TrajTok~\citep{zhang2026trajtok} revisits the tokenizer, building a vocabulary in which tokens lie on a regular grid of displacements, and holds the highest WOSAC score of any SMART-based model trained without reinforcement learning. We post-train it with its tokenizer and architecture unchanged, starting from its pre-trained checkpoint~\citep{zhang2026trajtok}. Every model in this line is trained by imitation of logged driving, which is the starting point our post-training assumes.

\paragraph{Reinforcement learning for traffic agents.}
\citet{lu2023imitation} showed the limits of pure imitation on difficult driving and added a reinforcement term to a behavior-cloning objective.
Later work approaches post-training from several directions: closed-loop rule-compliance rewards~\citep{zhang2023learning}, human preferences~\citep{cao2024reinforcement}, fine-tuning for agent behavior~\citep{peng2024improving}, dense rewards
derived from the evaluation metric~\citep{Ahmadi_2026_CVPR}, and adversarial imitation with a decomposed discriminator~\citep{guo2026decompgail}. 
SMART-R1~\citep{pei2026advancing} likewise takes the benchmark metric as its reward, but optimizes it by subtracting a fixed threshold instead of comparing rollouts within a group.
These methods differ in what the reward is and agree on where it is placed: scenes are drawn from the full training set, and which scenes the reward ends up acting on is never examined. We treat that region as a design variable, fixed before training, and ask what reward maximization does to the spread of the policy's rollouts once the reward is placed there.

\paragraph{Difficulty and the long tail.}
Stratifying driving data by difficulty is established practice. \citet{makansi2021exposing} score difficulty by the error of a constant-velocity predictor, \citet{chen2026ecosim} by a pre-trained simulator's own likelihood, and \citet{bronstein2023embedding} use difficulty to select training data for a planner.
A parallel line constructs difficult scenes instead of mining them~\citep{wang2021advsim,rempe2022generating}. 
We use a difficulty partition differently: not as a curriculum that re-ranks scenes during training, but as the fixed domain of the post-training objective, so that its gains can be attributed to where the reward was placed.

\paragraph{Selection and diversity in post-training.}
Language-model post-training has two lines of remedy for groups whose rollouts all agree. One selects prompts: DAPO~\citep{yu2025dapo} drops groups that yield no gradient, and LILO~\citep{NEURIPS2025_45d58239} prioritizes questions with the highest success variance.
The other rewards diversity across the group: it clusters responses with a learned semantic classifier and rewards the rare ones~\citep{li2025jointly}, reweights toward unlikely correct answers~\citep{he2025rewarding}, or builds preference pairs from the most diverse high-quality responses~\citep{lanchantin2025diverse}. Outside language models, quality-diversity optimization~\citep{pugh2016quality} has long kept a population of distinct high-performing solutions.
Both lines share two premises: a case the model always fails is set aside for now, and spread is a means to one better answer. Neither premise holds for us. The scenes we target are exactly the ones the model always fails, and for a simulator the spread is the output itself, since the benchmark scores the distribution of its rollouts rather than any single one. We therefore keep those scenes and reward spread directly, measuring it between joint trajectories rather than on tokens, and gating the diversity bonus by realism because there is no verifier.

\begin{figure}[t]
\centering
\includegraphics[width=\linewidth]{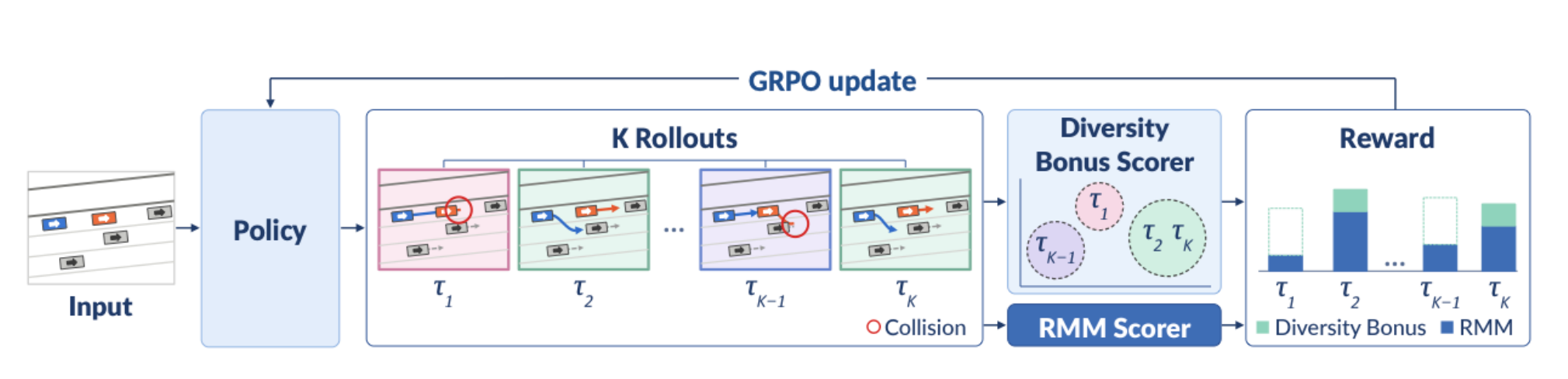}
\caption{The RePT post-training step. The policy decodes $K$ rollouts of one scene. The RMM scorer gives each its realism $q_k$; the diversity bonus scorer clusters them in trajectory space and gives $E_k=\sqrt{K/n_k}$, where $n_k$ is the size of the rollout's cluster. The reward (right) stacks realism (blue) and bonus (green). Here the two rollouts that collided (red and purple) stand alone, but their realism falls more than $m$ below the group mean, so their bonus is gated to zero (empty dashed bars): standing apart by colliding earns nothing. GRPO turns the rewards into group-relative advantages.}
\label{fig:arch}
\end{figure}

\section{Method}
\label{sec:method}

\autoref{fig:arch} shows the post-training step. The policy $\pi_\theta$ is initialized from the pre-trained TrajTok, with tokenizer and architecture left as they are; post-training changes its weights. Each step takes a batch of scenes and, for each scene $s$ with $N_s$ agents, samples $K$ rollouts $\tau_1,\dots,\tau_K$ of $T$ steps from the current policy. Every rollout is scored with the WOSAC realism meta metric (RMM, Appendix~\ref{apdx:rmm}) evaluated on that rollout alone; $q_k = M(\tau_k)$ is the realism term of its reward.
Everything that follows is computed over the group of $K$ rollouts rather than over any single one: the group gives a relative advantage without a value network, and because its members are alternative futures of the same scene, it also shows how varied the policy's driving of that scene is.
Relative to running this objective on the full training set, RePT changes two things: which scenes enter training, and what a rollout is rewarded for.

\subsection{Targeting: a fixed pool of difficult scenes}
\label{sec:targeting}
Post-training is restricted to the scenes the supervised model handles worst. Before any policy update we score every training scene with TrajTok over 32 rollouts, as in evaluation, and take the lowest quartile by RMM as the pool. Difficulty is measured by the reward itself: a difficult scene is one where the supervised model earns little realism. The pool is fixed before training and never re-selected.



\subsection{Clustering and the diversity bonus}
Spread within a group is measured in trajectory space rather than on tokens (\autoref{fig:arch}), since token strings do not track maneuvers.
We stack the planar positions of all agents over all steps of rollout $k$ into a vector $v_k$, with one $(x,y)$ pair per agent per 10\,Hz step. We then normalize the distance between two rollouts so that it reads as a per-agent, per-step displacement,
\begin{equation}
\label{eq:dist}
d(j,k) \;=\; \frac{\lVert v_j - v_k \rVert_2}{\sqrt{N_s T}} .
\end{equation}
A single greedy pass in sampling order assigns each rollout to the first cluster whose representative lies within $\tau_{\mathrm{div}}$ of it, or opens a new cluster with itself as representative; $n_k$ is the size of the cluster containing rollout $k$, counting every rollout regardless of its realism. A rollout in a cluster of its own receives a larger bonus than one that shares its cluster with other rollouts:
\begin{equation}
\label{eq:bonus}
E_k \;=\;
\begin{cases}
\sqrt{K / n_k}, & q_k \ \geq\ \bar{q} - m,\\[2pt]
0, & \text{otherwise,}
\end{cases}
\qquad \bar{q} \;=\; \frac{1}{K}\sum_{j} q_j ,
\end{equation}
so a rollout that meets the condition on $q_k$ receives the largest bonus, $\sqrt{K}$, when it is alone in its cluster ($n_k = 1$), and the smallest, $1$, when all $K$ rollouts fall into a single cluster ($n_k = K$). This condition is a realism gate: a rollout whose realism falls more than a margin $m$ below the group mean earns no bonus. The gate stops the diversity bonus from rewarding degenerate behavior that merely happens to be far from everything else. The diversity bonus enters the reward additively,
\begin{equation}
\label{eq:reward}
R_k \;=\; q_k + \beta_{\mathrm{div}} E_k .
\end{equation}
Since the advantage below is standardized within the group, what matters for each term is how much it varies across the $K$ rollouts, not its absolute size. At the settings we use, the bonus and the realism term vary within a group on the same order, so both contribute to the advantage. Two cases show what the bonus does. (i) If all rollouts of a group fall into one cluster and pass the gate, they receive the same bonus, and every advantage is unchanged. On an easy scene, where the rollouts drive alike, the bonus therefore does nothing. (ii) If one rollout drives differently, it is alone in its cluster and receives a larger bonus than the others. Its advantage is then positive even when its realism is no higher than theirs, so the update makes the policy more likely to produce that rollout again, and it keeps being sampled in later steps.

\subsection{Group-relative objective and update}
Advantages are computed within the group, with a floor on the denominator:
\begin{equation}
\label{eq:adv}
A_k \;=\; \frac{R_k - \frac{1}{K}\sum_j R_j}
                {\max\!\left(\mathrm{std}_j(R_j),\ \sigma_{\min}\right)} .
\end{equation}
The floor matters on the scenes we target. Once a group has narrowed, its rewards differ only by noise, and without the floor that difference would be scaled up to the advantage a genuinely varied group produces. The floor leaves the numerator alone, so such a group updates the policy in proportion to how little its rollouts actually differ.
The advantage of a rollout is shared by all of its tokens, across every agent.
Not every agent-step is simulated: WOMD marks each agent as valid or not at each
step, and the invalid ones take no token. Let $w^i_{k,t}$ be $1$ where agent $i$ is valid at step $t$ and $0$ otherwise, $V_s$ the number of agent-steps that remain, and $a^i_{k,t}$ the token agent $i$ takes at step $t$. Then
\begin{equation}
\label{eq:loss}
\mathcal{L} \;=\; -\sum_{k=1}^{K}\frac{1}{V_s}
\sum_{i=1}^{N_s}\sum_{t=1}^{T} w^i_{k,t}\, A_k
\log \pi_\theta\!\left(a^i_{k,t}\right)
\;+\; \beta_{\mathrm{KL}}\,
\mathrm{KL}\!\left(\pi_\theta \,\|\, \pi_{\mathrm{ref}}\right).
\end{equation}
In each step the policy drives every scene of the batch $K$ times, the rollouts are scored, and one gradient step on the loss raises the probability of every token of a rollout with positive advantage and lowers it for a rollout with negative advantage, in proportion to the advantage, while the divergence term keeps the policy near the reference. The divergence term is estimated on one rollout per group, so the reference forward pass costs the same for any $K$.

\begin{table}[t]
\centering
\small
\caption{WOSAC 2025 test-split leaderboard, one submission per method. Best values in bold.}
\label{tab:leaderboard}
\begin{tabular*}{\linewidth}{@{\extracolsep{\fill}}lccccc@{}}
\toprule
Method & RMM $\uparrow$ & Kinematic $\uparrow$ & Interactive $\uparrow$ & Map-based $\uparrow$ & minADE $\downarrow$ \\
\midrule
SMART \citep{wu2024smart}
       & 0.7814 & 0.4854 & 0.8089 & 0.9153 & 1.393 \\
UniMM \citep{lin2026unimm}
       & 0.7829 & 0.4914 & 0.8089 & 0.9161 & 1.295 \\
CAT-K \citep{zhang2025closed}
       & 0.7846 & 0.4931 & 0.8106 & 0.9177 & 1.307 \\
TrajTok \citep{zhang2026trajtok}
       & 0.7852 & 0.4887 & 0.8116 & \textbf{0.9207} & 1.318 \\
RLFTSim \citep{Ahmadi_2026_CVPR}
       & 0.7857 & 0.4927 & 0.8129 & 0.9183 & 1.325 \\
SMART-R1 \citep{pei2026advancing}
       & 0.7858 & 0.4944 & 0.8110 & 0.9201 & \textbf{1.289} \\
DecompGAIL \citep{guo2026decompgail}
       & 0.7864 & 0.4919 & \textbf{0.8152} & 0.9176 & 1.421 \\
\midrule
\textbf{RePT (ours)}
       & \textbf{0.7879} & \textbf{0.4970} & 0.8140 & 0.9206 & 1.359 \\
\bottomrule
\end{tabular*}
\end{table}


\begin{table}[t]
\centering
\small
\caption{Ablation on the validation split, mean $\pm$ 95\% CI over 20 seeds. Best values in bold.}
\label{tab:ablation}
\begin{tabular*}{\linewidth}{@{\extracolsep{\fill}}lccccc@{}}
\toprule
Model & RMM $\uparrow$ & Kinematic $\uparrow$ & Interactive $\uparrow$ & Map-based $\uparrow$ & minADE $\downarrow$ \\
\midrule
\textsc{Base}     & 0.7871\ci{.0001} & 0.4890\ci{.0001} & 0.8144\ci{.0002} & \textbf{0.9225}\ci{.0004} & \textbf{1.264}\ci{.0005} \\
\textsc{Full}     & 0.7869\ci{.0001} & 0.4872\ci{.0001} & 0.8153\ci{.0002} & 0.9216\ci{.0003} & 1.276\ci{.0004} \\
\textsc{Full+Div} & 0.7875\ci{.0001} & 0.4891\ci{.0001} & 0.8157\ci{.0002} & 0.9217\ci{.0003} & 1.294\ci{.0005} \\
\textsc{Easy+Div} & 0.7858\ci{.0001} & 0.4873\ci{.0001} & 0.8149\ci{.0002} & 0.9189\ci{.0003} & 1.312\ci{.0004} \\
\textsc{Random+Div} & 0.7874\ci{.0001} & 0.4885\ci{.0001} & 0.8165\ci{.0002} & 0.9207\ci{.0003} & 1.318\ci{.0003} \\
\textsc{Hard}     & 0.7873\ci{.0002} & 0.4883\ci{.0001} & 0.8161\ci{.0001} & 0.9210\ci{.0004} & 1.299\ci{.0004} \\
\textsc{Hard+Ent} & 0.7872\ci{.0002} & 0.4885\ci{.0001} & 0.8165\ci{.0003} & 0.9203\ci{.0002} & 1.301\ci{.0004} \\
\textsc{Hard+Dist} & 0.7874\ci{.0002} & 0.4894\ci{.0001} & 0.8163\ci{.0004} & 0.9205\ci{.0003} & 1.303\ci{.0005} \\
\textsc{RePT w/o gate} & 0.7869\ci{.0001} & 0.4891\ci{.0001} & 0.8156\ci{.0002} & 0.9201\ci{.0002} & 1.309\ci{.0003} \\
\textsc{RePT}     & \textbf{0.7882}\ci{.0002} & \textbf{0.4897}\ci{.0001} & \textbf{0.8171}\ci{.0002} & 0.9217\ci{.0004} & 1.274\ci{.0004} \\
\bottomrule
\end{tabular*}
\end{table}

\section{Experiments}

\subsection{Setup}
\label{sec:setup}
We evaluate on WOSAC 2025 over WOMD. Each scene gives one second of history, and the policy drives every valid agent jointly for the following eight seconds at $10\,\mathrm{Hz}$, 16 motion tokens per agent. This is repeated for 32 rollouts, and the metrics compare the distribution they form against the logged trajectory (Appendix~\ref{apdx:dataset}).

Leaderboard standings are computed by the evaluation server on the held-out test split, whose logged trajectories we cannot see. Every ablation and analysis uses the validation split; scoring all $44{,}097$ scenes is costly, so following prior practice~\citep{zhang2025closed,pei2026advancing, guo2026decompgail} we use the same 880-scene subset for every configuration. 

\paragraph{Configurations.} Crossing the training pool with the diversity bonus gives four post-trained models: \textsc{Full} and \textsc{Full+Div} train on all scenes, \textsc{Hard} on the fixed lowest quartile without the diversity bonus, and \textsc{RePT} on that quartile with the bonus. \textsc{Easy+Div} trains on the highest quartile with the bonus, and \textsc{Random+Div} on a random quarter of each quartile with the bonus, as controls. All start from the same supervised checkpoint, \textsc{Base}. To compare the bonus with simpler diversity terms and to isolate its realism gate, we also train three variants on the same hardest-quartile pool: \textsc{Hard+Ent} adds token-level entropy regularization, \textsc{Hard+Dist} replaces clustering with the mean trajectory distance to the other rollouts, and \textsc{RePT w/o gate} removes the realism gate. Their results are included in \autoref{tab:ablation} and \autoref{tab:quartile}, and their settings are given in Appendix~\ref{apdx:simpler}.

\paragraph{Difficulty bins.} Where results are split by difficulty, the 880 scenes are ranked by the RMM of \textsc{Base} and cut into four bins of 220, Q1 being the hardest. This is the score that defines the training pool, so difficulty means the same thing in training and evaluation.

\paragraph{Uncertainty.} Each configuration is evaluated with 20 seeds. Tables report the mean over seeds, and intervals, where shown, are 95\% confidence intervals across seeds.

\paragraph{minADE.} Minimum Average Displacement Error is the error of whichever of the 32 rollouts lands closest to the logged trajectory. At a fixed sample budget it depends on how tightly a policy concentrates its samples, so it measures a different axis than realism, and we use it to read the sample distribution of a policy.

\subsection{Implementation details}
\label{sec:impl}
\paragraph{Objective settings.}
We sample $K = 4$ rollouts per scene. The diversity bonus is weighted by
$\beta_{\mathrm{div}} = 0.2$, the clustering threshold is
$\tau_{\mathrm{div}} = 3.0$, and the realism gate uses a margin of $m = 0.03$.
When advantages are standardized within a group, the denominator is floored at
$\sigma_{\min} = 0.02$. The divergence term against the
reference policy is weighted by $\beta_{\mathrm{KL}} = 0.1$; the reference is a
frozen copy of the policy at the start of post-training and is never updated. The remaining details are given in Appendix~\ref{apdx:implementation}. Compute costs are reported in Appendix~\ref{apdx:cost}.



\subsection{Quantitative results}

\paragraph{Leaderboard.}
\autoref{tab:leaderboard} reports results on the WOSAC 2025 test split. \textsc{RePT} reaches the best RMM among existing methods (0.7879, vs.\ 0.7864 for the next best). Compared with TrajTok, the supervised model we post-train, \textsc{RePT} gains 0.0027 in RMM. Its kinematic score rises by 0.0083 and its interactive score by 0.0024, and its map-based score is unchanged. RMM weights these three scores by 0.20, 0.45 and 0.35 (Appendix~\ref{apdx:rmm}), so 0.0017 of the RMM gain comes from kinematics, 0.0011 from interaction, and none from map compliance.

\paragraph{Interaction gain.}
The interaction gain is the one our method is designed to produce, and it is about the same on the validation subset: there the interactive score rises by 0.0027 over \textsc{Base} (\autoref{tab:ablation}), which contributes 0.0012 to RMM, against 0.0011 on the test split. It is not traded against map compliance: the map-based score is unchanged from TrajTok. This differs from the other post-trained entries. DecompGAIL and RLFTSim also raise their interactive scores, but their map-based scores fall below TrajTok's by 0.0031 and 0.0024.

\paragraph{Kinematic gain across splits.}

The kinematic score, by contrast, rises much more on the test split than on the validation subset: by 0.0083 over TrajTok on test, but by only 0.0007 over \textsc{Base} on the subset. We think the two splits contain different kinds of scenes. Going from the subset to the test split, \textsc{Base} is lower on the interactive and map-based scores but the same on kinematics, so the test split appears to hold more scenes with contested interactions. Those are the scenes where the diversity bonus spreads the rollouts out, and the kinematic score rewards that spread: it checks whether the speeds and accelerations of the 32 rollouts include the logged one, which happens more often when the rollouts are spread. This is our interpretation, not a measured result; the interaction gain does not depend on it.




\paragraph{minADE.}
minADE is higher than TrajTok's, that is, worse. \autoref{tab:ablation} shows, however, that on the hardest-quartile pool the diversity bonus itself lowers minADE, from 1.299 (\textsc{Hard}) to 1.274 (\textsc{RePT}). Split by difficulty, \textsc{RePT} is below \textsc{Hard} on all four quartiles, and on the hardest quartile it has the lowest minADE, about the same as \textsc{Base} (1.678 vs.\ 1.679). Most of its increase over \textsc{Base} comes from the easiest quartile, where \textsc{Hard} rises even more (Appendix~\ref{apdx:more}).

\subsection{Targeting and the diversity bonus}

\paragraph{Both changes are needed.}
\autoref{tab:ablation} crosses the training pool with the presence of the diversity bonus. \textsc{Full} leaves RMM almost unchanged from \textsc{Base} (0.7869 vs.\ 0.7871). \textsc{RePT} raises it most (+0.0011), and by more than the gains of \textsc{Hard} (+0.0002) and \textsc{Full+Div} (+0.0004) over \textsc{Base} combined; neither change is sufficient on its own.
The two controls isolate where the bonus is placed. \textsc{Random+Div} matches \textsc{RePT} in pool size and bonus and differs only in which scenes it holds; it stays close to \textsc{Full+Div} (0.7874 vs.\ 0.7875) and below \textsc{RePT} (0.7882), so a smaller pool does not by itself produce the gain. \textsc{Easy+Div} has the lowest RMM of all (0.7858) and is also worse than \textsc{Base} on map compliance (0.9189 vs.\ 0.9225) and minADE (1.312 vs.\ 1.264). Among the three pools of the same size, RMM follows the difficulty of the pool, and the same objective gives the best row of the table when trained on the hardest quartile and the worst when trained on the easiest.

\paragraph{Effect on each score.}
The kinematic, interactive and map-based scores show what each change does. Without the diversity bonus, \textsc{Full} and \textsc{Hard} fall below \textsc{Base} on the kinematic score (0.4872 and 0.4883 vs.\ 0.4890): reward maximization narrows the rollouts of a group, and the kinematic likelihoods, which rise when the rollouts cover the logged value, fall as the rollouts narrow. With the bonus, \textsc{Full+Div} and \textsc{RePT} recover it. \textsc{Easy+Div} does not, since on scenes whose rollouts already agree the bonus seldom has anything to separate, and \textsc{Random+Div} recovers only part of it. The interactive score rises in every configuration, more with targeting, and more still once the diversity bonus is added. The map-based score falls a little in every configuration; on the full pool and the hardest-quartile pool the bonus does not add to the fall, and \textsc{Easy+Div} falls the most.

\paragraph{Effect on minADE.}
minADE is where the effect of the diversity bonus depends on the pool: \textsc{RePT} is below \textsc{Hard} (1.274 vs.\ 1.299), while \textsc{Full+Div} is above \textsc{Full} (1.294 vs.\ 1.276). The two pools hold different scenes. On a difficult scene the supervised model settles on the average of the resolutions the scene admits; when the diversity bonus pulls the rollouts apart, one branch takes the resolution the logged trajectory took, and minADE falls. On a scene the supervised model already handles, its rollouts are all plausible and differ only in small ways, so a rollout can stand apart only by moving away from the logged trajectory, and as long as it remains plausible it passes the realism gate and is rewarded. The hardest-quartile pool excludes scenes of this second kind, and there the diversity bonus lowers minADE. The full pool includes them, and there minADE rises even as RMM gains from the spread the kinematic likelihoods reward; \textsc{Random+Div}, whose pool holds them in the same share, is higher than \textsc{Full+Div} (1.318 vs.\ 1.294). \textsc{Easy+Div}, which trains on them alone, also has a higher minADE than \textsc{Full+Div} (1.312 vs.\ 1.294). What the diversity bonus does depends on where it is placed, and targeting decides where.

\paragraph{Simpler diversity terms.}
None of the three variants raises RMM above \textsc{Hard} by more than 0.0001 (0.7869--0.7874), and none lifts Q1 above \textsc{Base} (\autoref{tab:quartile}). Entropy regularization widens each agent's token distribution but not the choice between maneuvers, so Q1 stays at the level of \textsc{Hard}. The mean-distance bonus spreads the rollouts, raising the kinematic score most among the variants (0.4894), but it rewards spread itself rather than distinct resolutions, and neither Q1 nor minADE improves. Without the gate, rollouts that stand apart by losing realism are rewarded as well, and the map-based score and Q1 fall the most (0.9201, 0.7144). Only clustering and the gate together lift the hardest quartile.

\subsection{Where the gain falls with difficulty}
\label{sec:difficulty}

\begin{wrapfigure}{r}{0.46\textwidth}
\vspace{-\intextsep}
\centering
\includegraphics[width=0.40\textwidth]{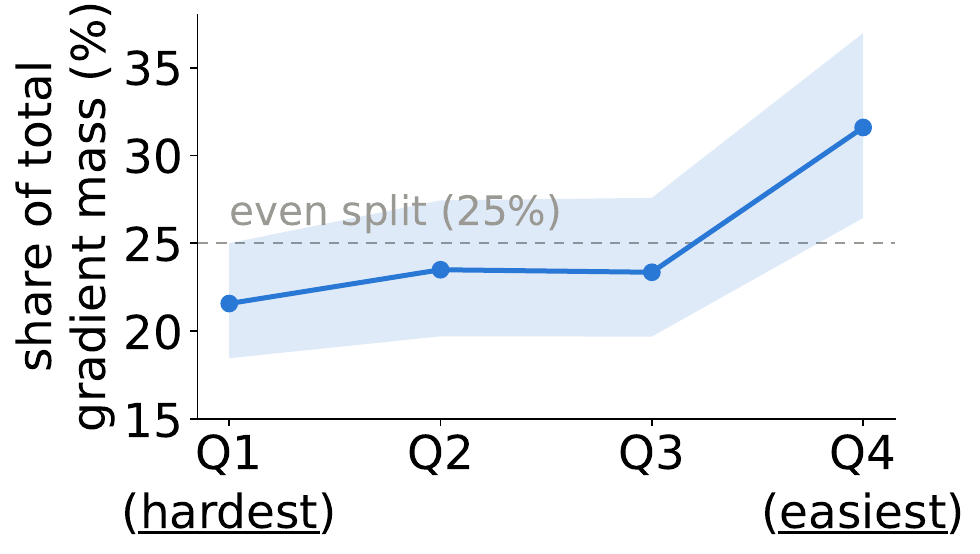}
\vspace{-8pt}
\caption{Share of the total gradient mass (the sum of per-scene gradient norms) by difficulty quartile, measured at the supervised checkpoint. The quartiles hold equally many scenes, so 25\% is the even split; the band is a bootstrap 95\% interval.}
\label{fig:gradient}
\vspace{-10pt}
\end{wrapfigure}

\paragraph{Where the gradient goes.}
The learning signal is already uneven across the difficulty bins before any update is taken. At the supervised checkpoint we backpropagate each sampled scene alone, record the norm of its gradient, and compute each quartile's share of the summed norm; with equally many scenes per quartile, a signal independent of difficulty would give each a quarter. \autoref{fig:gradient} shows the easiest quartile taking more than its share and the hardest less. Measuring each quartile's contribution to the summed gradient, which accounts for gradients that align or cancel, gives the same picture more sharply (Appendix~\ref{apdx:grad}). The update leans toward the scenes the policy already handles before the objective has been optimized at all.

\paragraph{Narrowing on difficult scenes.}
The signal that does reach the difficult scenes narrows their rollouts. Reward maximization sharpens the policy on every scene: the rollout that scores highest is reinforced and the others stop being drawn~\citep{yue2025does}. On an easy scene the rollouts already sit in one cluster near the logged trajectory, so sharpening keeps what is already right. On a difficult scene the rollouts spread over several clusters, one for each way the model has half-learned to resolve it, and none of them scores well yet. Whichever scores a little higher is kept, the rest are dropped, and the right resolution may be among the dropped.
\autoref{tab:ablation} shows evidence of this narrowing: the kinematic score, which falls when the rollouts stop covering the logged value, is below \textsc{Base} in \textsc{Full} and \textsc{Hard}. The bonus rewards a rollout for being in a cluster of its own, so the alternatives keep being sampled long enough for the reward to find the one that clears the interaction. The clusters remain, and the kinematic score recovers in \textsc{Full+Div} and \textsc{RePT}. On the full pool the bonus leaves the RMM of Q4 unchanged: \textsc{Full} and \textsc{Full+Div} tie there in \autoref{tab:quartile}. \autoref{tab:div_q1} measures this directly on the hardest quartile. Without the bonus, \textsc{Hard} keeps fewer distinct clusters among the 32 rollouts than \textsc{Base} (7.83 vs.\ 10.35) and a smaller spread, while \textsc{RePT} keeps both at the level of \textsc{Base}. \textsc{RePT} is also the only model that substantially lowers the collision rate (19.03\% vs.\ 25.16\%). During training, the number of clusters per group falls steadily under \textsc{Hard} but not under \textsc{RePT} (Appendix~\ref{apdx:diversity}).

\begin{table}[t]
\centering
\small
\caption{RMM by difficulty quartile on the validation split. The 880 scenes are split into four bins of 220 by the RMM of \textsc{Base}. Rows above the line are the configurations of \autoref{tab:ablation}; rows below it are published post-training methods applied to \textsc{Base}. Mean $\pm$ 95\% CI over 20 seeds; best in bold.}
\label{tab:quartile}
\begin{tabular*}{\linewidth}{@{\extracolsep{\fill}}lcccc@{}}
\toprule
Model & Q1 (hardest) & Q2 & Q3 & Q4 (easiest) \\
\midrule
\textsc{Base}     & 0.7162\ci{.0004} & 0.7786\ci{.0002} & 0.8054\ci{.0001} & 0.8483\ci{.0001} \\
\textsc{Full}     & 0.7143\ci{.0004} & 0.7789\ci{.0001} & 0.8057\ci{.0002} & \textbf{0.8488}\ci{.0001} \\
\textsc{Full+Div} & 0.7136\ci{.0004} & 0.7801\ci{.0002} & \textbf{0.8074}\ci{.0001} & \textbf{0.8488}\ci{.0001} \\
\textsc{Easy+Div} & 0.7077\ci{.0004} & 0.7796\ci{.0002} & \textbf{0.8074}\ci{.0001} & 0.8485\ci{.0001} \\
\textsc{Random+Div} & 0.7142\ci{.0003} & 0.7801\ci{.0003} & 0.8068\ci{.0001} & 0.8485\ci{.0001} \\
\textsc{Hard}     & 0.7149\ci{.0005} & 0.7809\ci{.0002} & 0.8059\ci{.0002} & 0.8474\ci{.0001} \\
\textsc{Hard+Ent} & 0.7147\ci{.0002} & 0.7810\ci{.0002} & 0.8061\ci{.0002} & 0.8471\ci{.0002} \\
\textsc{Hard+Dist} & 0.7146\ci{.0002} & \textbf{0.7811}\ci{.0002} & 0.8060\ci{.0002} & 0.8480\ci{.0002} \\
\textsc{RePT w/o gate} & 0.7144\ci{.0002} & 0.7796\ci{.0002} & 0.8064\ci{.0002} & 0.8472\ci{.0002} \\
\textsc{RePT}     & \textbf{0.7179}\ci{.0005} & 0.7810\ci{.0002} & 0.8059\ci{.0001} & 0.8481\ci{.0001} \\
\midrule
SMART-R1~\citep{pei2026advancing}    & 0.7148\ci{.0005} & 0.7784\ci{.0001} & 0.8069\ci{.0001} & \textbf{0.8488}\ci{.0001} \\
DecompGAIL~\citep{guo2026decompgail} & 0.7150\ci{.0005} & 0.7794\ci{.0002} & 0.8067\ci{.0001} & 0.8487\ci{.0001} \\
\bottomrule
\end{tabular*}
\end{table}

\begin{table}[t]
\centering
\small
\caption{Collision rate and diversity of the 32 rollouts on the hardest quartile (Q1) of the validation subset. Collision rate is the fraction of the 32 rollouts with at least one collision. Spread is the mean pairwise distance of \autoref{eq:dist}; clusters are counted with the training rule ($\tau_{\mathrm{div}} = 3.0$). All models are in Appendix~\ref{apdx:diversity}.}
\label{tab:div_q1}
\begin{tabular*}{\linewidth}{@{\extracolsep{\fill}}lccc@{}}
\toprule
Model & Collision rate $\downarrow$ & Spread $\uparrow$ & \# Clusters $\uparrow$ \\
\midrule
\textsc{Base}  & 25.16\% & 4.03 & 10.35 \\
\textsc{Full}  & 25.56\% & 3.56 & 9.90 \\
\textsc{Hard}  & 25.01\% & 3.31 & 7.83 \\
\textsc{RePT}  & \textbf{19.03\%} & \textbf{4.05} & \textbf{10.42} \\
\midrule
SMART-R1~\citep{pei2026advancing}    & 25.24\% & 3.86 & 10.04 \\
DecompGAIL~\citep{guo2026decompgail} & 24.42\% & 3.93 & 10.15 \\
\bottomrule
\end{tabular*}
\end{table}

\paragraph{The hardest quartile.}
\autoref{tab:quartile} shows the result for the difficult scenes. \textsc{Full} and \textsc{Full+Div} leave Q1 below \textsc{Base} (0.7143 and 0.7136 vs.\ 0.7162), and so do SMART-R1 and DecompGAIL on the same base (0.7148 and 0.7150). These are four objectives (group-relative, group-relative with a diversity term, threshold-based, adversarial), and none of them lifts Q1. Aiming the realism reward at those scenes does not lift Q1 either: \textsc{Hard} also falls below \textsc{Base} (0.7149). Only \textsc{RePT} rises above \textsc{Base} (0.7179), and Q1 is where \textsc{RePT} and \textsc{Hard} differ most. Both exceed \textsc{Base} on the middle quartiles, most on the second, and on Q4 the cost of restricting the pool shows and the bonus reduces it. 

\paragraph{Placement versus pool size.}

The three pools of the same size separate the effect of placement from that of pool size. With the same bonus, \textsc{RePT} lifts Q1, \textsc{Random+Div} leaves it below \textsc{Base} as \textsc{Full+Div} does, and \textsc{Easy+Div} leaves it lowest of all. Training on fewer scenes does not help Q1 unless those scenes are chosen by difficulty, and spread learned on scenes whose rollouts already agree does not carry the structure the difficult scenes need.
None of the reward definitions we tested lifts the hardest quartile unless it is placed there. The same pattern holds on a second backbone, CAT-K~\citep{zhang2025closed}, and with pools of 12.5\% and 50\% (Appendix~\ref{apdx:robust}); in our setting, re-selecting the pool every 10k steps did not lift Q1 (Appendix~\ref{apdx:rolling}).

\begin{figure}[t]
\centering
\includegraphics[width=\linewidth]{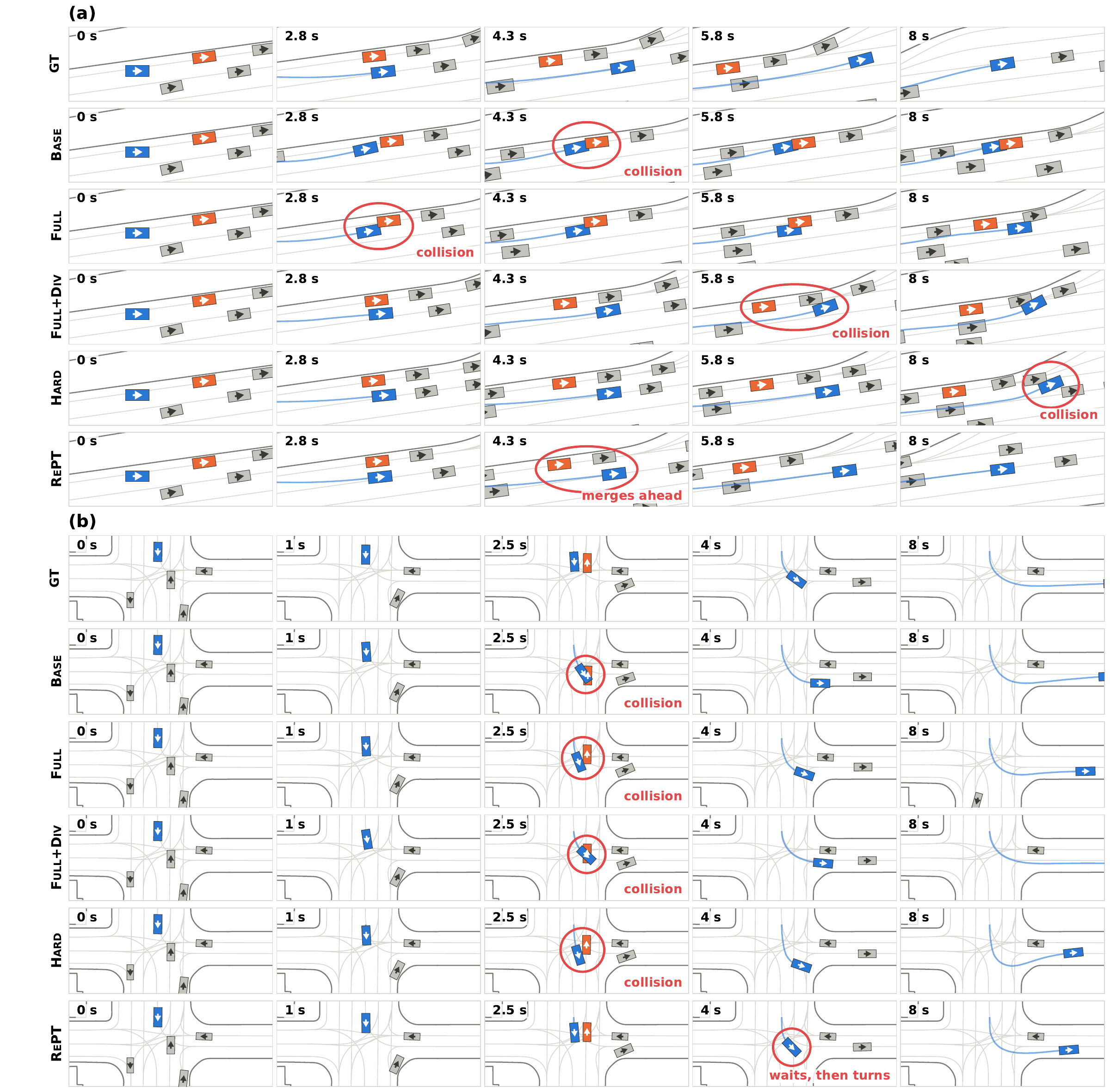}
\caption{Two scenes from the hardest quartile: (a) a dense merge, (b) an unprotected left turn. Rows: logged trajectory, then \textsc{Base}, \textsc{Full}, \textsc{Full+Div}, \textsc{Hard} and \textsc{RePT}; columns advance in time. Each row shows one rollout of the configuration. Blue is the agent of interest, orange the vehicle it interacts with. Red circles mark the collision in each row that collides and the resolution in the \textsc{RePT} row.}
\label{fig:qualitative}
\end{figure}

\subsection{Qualitative results}

\autoref{fig:qualitative} shows two scenes from the hardest quartile, a dense merge and an unprotected left turn. Each admits two resolutions, yield or go first, wait or proceed, and the supervised model commits to neither: trained by maximum likelihood, it settles on the average of the two, which in a merge is worse than either. In~(a) it neither yields to the mainline vehicle nor pulls ahead of it and collides; in~(b) it enters the intersection without waiting and collides with the oncoming vehicle. Collision ties for the largest weight in RMM, so a scene where the model collides in most of its rollouts lands in the lowest quartile; that is what makes these scenes hard. The \textsc{Base} row shows one such rollout: it slows down, speeds up, and collides.

The \textsc{Full}, \textsc{Full+Div} and \textsc{Hard} rows all still collide. \textsc{Full} and \textsc{Full+Div} resolve neither scene; the reward placed over the full set went mostly to scenes the model already handled, and what the bonus taught there does not carry over. \textsc{Hard} aimed the reward at scenes of exactly this kind and still collides. As \autoref{sec:difficulty} describes, its group has narrowed onto one failing behavior, and rollouts on the same path score alike, so there is nothing left to rank. \autoref{tab:quartile} shows the same at scale, where each of these three leaves Q1 below \textsc{Base}.

The bonus changes what a rollout is rewarded for. A rollout that brakes or accelerates more decisively than the other rollouts in its group leaves their cluster. It is rewarded for standing apart even before it has cleared the interaction, as long as its realism stays within the margin of the group. It keeps being drawn, and once it does clear the interaction the collision term rewards it and the policy commits to that resolution.

The \textsc{RePT} row shows the result. In~(a) the rollout accelerates and merges ahead of the mainline vehicle; in~(b) it waits at the stop line for the oncoming vehicle to pass and then turns. Neither slows down and speeds up again on the way. The alternatives that survive are drivable because of the gate: a rollout that stood apart by leaving the lane would have lost its realism and with it the bonus. Appendix~\ref{apdx:comparison} compares the same scenes under post-training methods.

\section{Conclusion}

This paper treats \emph{where the reward acts} as a design variable in reinforcement learning post-training for traffic simulation. A reward placed over the full training set is easiest to earn on the scenes the policy already handles, so post-training refines what imitation learned and leaves the difficult interactions as they were. RePT fixes the region where the supervised model is weakest before training, post-trains only there, and pairs this targeting with a realism-gated diversity bonus.

RePT reaches the best RMM on WOSAC 2025, with the interactive score up and map compliance unchanged. On the validation split, every full-pool configuration, two published methods included, leaves the hardest quartile below the supervised model; so do targeting without the bonus and the same objective on a random pool of the same size, and so, worst of all, does the same objective placed on the easiest quartile. Only targeting the hardest quartile with the bonus lifts it. None of the reward definitions we tested lifts that quartile unless it is placed there.

The qualitative results show why. On a difficult scene the realism reward alone narrows the group onto one behavior that need not clear the interaction, while the bonus keeps the alternatives sampled until the reward can tell them apart. A simulator's output is a distribution, and a planner under test should face the range of behaviors it would meet on the road, not one averaged behavior.

\paragraph{Limitations and future work.}
Restricting post-training to the lowest quartile is a design choice, and where the boundary should fall is open. The bonus measures diversity by one distance in trajectory space, which may not capture every kind of multimodality, and the reward is a proxy for realism, so implausibility it does not measure is not addressed.

\subsection*{AI use statement}

In this work, we used generative AI tools (Claude, Anthropic) for the following tasks with
required disclosure: (i)~implementing methods---the algorithms and model architecture were
designed by the authors, and the AI assistant was used to help write portions of the
implementation code based on these designs; (ii)~providing feedback on research methodology
and experimental design, such as suggesting ablations and baselines; (iii)~assisting in the
interpretation of experimental results; and (iv)~translating parts of the manuscript into English. We did not use generative AI tools to generate synthetic datasets,
develop theoretical models or conceptual frameworks, formulate mathematical claims, write
proofs or provide ingredients for proofs, propose or refine research hypotheses, clean or
reformat datasets, or perform qualitative or thematic data analysis.
Additionally, we used generative AI tools for tasks with recommended disclosure, namely drafting and editing parts of the manuscript to improve readability, assisting in creating figures, and searching for and summarizing related literature and brainstorming research ideas.

We have reviewed all AI-assisted work. AI-assisted code was validated with unit tests and
sanity checks on its outputs, and the full experimental pipeline was verified by reproducing
the reported results of baseline methods before running our own experiments. All AI-edited
and AI-translated text was reviewed by all authors to ensure that it preserves the intended
meaning and technical accuracy. References and claims suggested by the AI assistant were
checked against the original sources, and no reference was included without verification
by the authors. Feedback on methodology and result interpretation was treated as input for
discussion only; all experimental design choices, analyses, and conclusions were made by
the authors. We take responsibility for the final content of this work, including text,
claims, or artifacts produced with the aid of generative AI.

\subsection*{Ethics statement}

This work uses only the publicly available Waymo Open Motion Dataset,
accessed under its non-commercial research license; no new data were collected, and the study
involves no human subjects. The agents we train are intended solely for the closed-loop evaluation
of autonomous-driving systems in simulation. Because RePT uses the WOSAC realism metric as its reward, gains on that
metric should not be read as a guarantee of realism or safety beyond what the metric measures. We are not aware of other ethical concerns raised by this work.

\subsection*{Reproducibility statement}

The post-training objective is fully specified in \autoref{sec:method}: the trajectory-space
distance (\autoref{eq:dist}), the clustering rule and the realism-gated diversity bonus
(\autoref{eq:bonus}), the reward (\autoref{eq:reward}), the group-relative advantage with its floor
(\autoref{eq:adv}), and the loss with the divergence term (\autoref{eq:loss}). The construction of
the fixed pool of difficult scenes---scoring every training scene with the supervised model over 32
rollouts and keeping the lowest quartile by RMM---is described in \autoref{sec:targeting} and
Appendix~\ref{apdx:implementation}, together with the two control pools. All hyperparameters of the objective ($K$,
$\beta_{\mathrm{div}}$, $\tau_{\mathrm{div}}$, $m$, $\sigma_{\min}$, $\beta_{\mathrm{KL}}$) are
given in \autoref{sec:impl}, and the optimizer, learning rate, gradient clipping, batch composition,
number of steps, and hardware are given in Appendix~\ref{apdx:implementation};
Appendix~\ref{apdx:sensitivity} reports the sensitivity of the results to the diversity
hyperparameters. The supervised starting point is a pre-trained TrajTok checkpoint that
we reproduced from the authors' public code release, with tokenizer, architecture, and training
recipe unchanged. Appendix~\ref{apdx:dataset} details the dataset splits, the WOSAC evaluation
protocol, and the composition and weights of the realism meta metric; validation-split metrics are
computed with the official Waymo Open Dataset evaluation code, and test-split results are produced
by the WOSAC evaluation server. The validation subset and the difficulty quartiles used for all
ablations are defined in \autoref{sec:setup}, and per-component
results are reported in Appendix~\ref{apdx:components}.

\subsection*{Acknowledgments}

This work was partly supported by the ICT Creative Consilience Program through the Institute of Information \& Communications Technology Planning \& Evaluation (IITP) grant funded by the Korea government (MSIT) (IITP-2026-RS-2020-II201819); by the Institute of Information \& Communications Technology Planning \& Evaluation (IITP) grant funded by the Korea government (MSIT) (IITP-2026-RS-2026-25615490, AI Star Fellowship Support Program); by the Institute of Information \& Communications Technology Planning \& Evaluation (IITP, AI Computing Support Project for R\&D) grant funded by the Korea government (MSIT) (RS-2026-25505492, High-Performance Research AI Computing Infrastructure Support at the 2 PFLOPS Scale); and by the National Supercomputing Center with supercomputing resources including technical support (KSC-06-2026-CRE-10458).

\bibliography{iclr2027_conference}
\bibliographystyle{iclr2027_conference}

\appendix
\section{Appendix}
\subsection{WOMD and WOSAC 2025}

\paragraph{Dataset.}
\label{apdx:dataset}
The Waymo Open Motion Dataset~\citep{ettinger2021large} contains $486{,}995$
training, $44{,}097$ validation and $44{,}920$ test scenes. Every scene is
recorded at $10\,\mathrm{Hz}$ and provides one second of observed history, eight
seconds of future motion, and a high-definition map with lanes, road boundaries
and traffic signals. Vehicles, pedestrians and cyclists appear together in a
scene; the number of agents designated for simulation varies from scene to
scene, with a median of 30 on the validation split.

\paragraph{Evaluation protocol.}
WOSAC~\citep{montali2023waymo} requires the policy to drive every designated
agent of a scene jointly. One second of observed history is given, and the
following eight seconds are generated at $10\,\mathrm{Hz}$, yielding 80 steps per
scene. This is repeated for 32 independent rollouts, and the metrics compare the
distribution formed by those 32 rollouts against the logged trajectory. What is
evaluated is therefore the distribution a policy generates, not the accuracy of
any single trajectory.

\paragraph{The realism meta metric.}
\label{apdx:rmm}
RMM of WOSAC 2025 is a weighted sum of ten component
likelihoods. Each component measures how well a quantity computed from the
simulated trajectories agrees with the distribution observed in logged driving,
and higher is more realistic. The components fall into three groups.

\emph{Kinematic} (weights summing to $0.20$) comprises the likelihoods of linear
speed, linear acceleration, angular speed and angular acceleration, each
weighted $0.05$. This group asks whether the motion profile of an individual
agent is consistent with human driving.

\emph{Interactive} (weights summing to $0.45$) comprises collision indication at
$0.25$, distance to the nearest object at $0.10$, and time to collision at
$0.10$. Collision indication shares the largest weight in the metric with offroad indication,
and coordination between agents is reflected in this group.

\emph{Map-based} (weights summing to $0.35$) comprises offroad indication at
$0.25$, distance to the road edge at $0.05$, and traffic light violation at
$0.05$. This group asks whether the driving respects the road structure and the
traffic controls.

The three groups sum to $1.0$, and RMM is the sum of the ten component
likelihoods under these weights. The per-group scores reported in our tables are
the weighted means within a group, that is, normalized by the sum of the weights
belonging to that group.

Minimum Average Displacement Error (minADE) is the average displacement error of
whichever of the 32 rollouts drawn for a scene lands closest to the logged
trajectory. It carries a weight of exactly zero in RMM and is not part of the
ranking criterion. At a fixed sample budget its value depends on how tightly a
policy concentrates its samples, so it measures a different axis than realism.

\subsection{Further implementation details}
\label{apdx:implementation}
\paragraph{Training pool.}
Before any policy update, the base model scores all $486{,}995$ scenes of the
training split, and the identifiers of the lowest realism quartile ---
$121{,}734$ scenes, $25.0\%$ of the split --- are written to a file. The file is
not regenerated during training, and every configuration that uses the lowest
quartile reads the same file. The full-pool configurations use all $486{,}995$
scenes. \textsc{Easy+Div} uses the highest realism quartile, and \textsc{Random+Div} a random quarter of each of the four quartiles; both pools are drawn once and written to a file in the same way.

\paragraph{Optimization and scale.}
Optimization uses Adam with a constant learning rate of $1 \times 10^{-5}$.
Gradients are clipped to an $L_2$ norm of $1.0$ over all trainable parameters.
Training runs on eight NVIDIA B200 GPUs and each rank processes two scenes, so
an optimizer step consumes 16 scenes. Post-training runs for $30{,}000$ steps.

\subsection{Per-component realism results}
\label{apdx:components}
\autoref{tab:ablation} reports RMM together with the three group summaries. A
group summary combines components that move in different directions inside it,
so it does not reveal which part of the metric post-training acts on. Here 	the configurations of \autoref{tab:ablation} are decomposed into all ten component likelihoods in \autoref{tab:components}.

\begin{table}[t]
\centering
\scriptsize
\setlength{\tabcolsep}{3pt}
\caption{Per-component WOSAC 2025 results on the validation split for the configurations of \autoref{tab:ablation}, mean over 20 seeds. The best value in each column is shown in bold.}
\label{tab:components}
\begin{tabular*}{\textwidth}{@{\extracolsep{\fill}}lccccccccccc@{}}
\toprule
Model
 & RMM $\uparrow$
 & \shortstack{Linear\\speed\\likeli. $\uparrow$}
 & \shortstack{Linear\\acc.\\likeli. $\uparrow$}
 & \shortstack{Angular\\speed\\likeli. $\uparrow$}
 & \shortstack{Angular\\acc.\\likeli. $\uparrow$}
 & \shortstack{Dist. to\\nearest\\obj. $\uparrow$}
 & \shortstack{Collision\\likeli.\\$\uparrow$}
 & \shortstack{Time to\\collision\\likeli. $\uparrow$}
 & \shortstack{Dist. to\\road edge\\likeli. $\uparrow$}
 & \shortstack{Offroad\\likeli.\\$\uparrow$}
 & \shortstack{Traffic\\light\\likeli. $\uparrow$} \\
\midrule
\textsc{Base}
 & 0.7871 & \textbf{0.3993} & 0.4047 & \textbf{0.5106} & 0.6414
 & \textbf{0.3973} & 0.9734 & \textbf{0.8342}
 & \textbf{0.6875} & \textbf{0.9575} & 0.9825 \\
\textsc{Full}
 & 0.7869 & 0.3944 & 0.4061 & 0.5080 & 0.6404
 & 0.3939 & 0.9774 & 0.8316
 & 0.6854 & 0.9565 & 0.9835 \\
\textsc{Full+Div}
 & 0.7875 & 0.3976 & 0.4071 & 0.5097 & 0.6421
 & 0.3956 & 0.9768 & 0.8329
 & 0.6853 & 0.9565 & \textbf{0.9838} \\
\textsc{Easy+Div}
 & 0.7858 & 0.3941 & 0.4066 & 0.5071 & 0.6415
 & 0.3947 & 0.9758 & 0.8327
 & 0.6838 & 0.9531 & 0.9835 \\
\textsc{Random+Div}
 & 0.7874 & 0.3964 & \textbf{0.4075} & 0.5088 & 0.6411
 & 0.3949 & 0.9784 & 0.8334
 & 0.6855 & 0.9553 & 0.9831 \\
\textsc{Hard}
 & 0.7873 & 0.3943 & 0.4064 & 0.5102 & 0.6424
 & 0.3953 & 0.9776 & 0.8332
 & 0.6857 & 0.9556 & 0.9833 \\
\textsc{RePT}
 & \textbf{0.7882} & 0.3978 & 0.4074 & \textbf{0.5106} & \textbf{0.6431}
 & 0.3968 & \textbf{0.9789} & 0.8329
 & 0.6858 & 0.9565 & 0.9835 \\
\bottomrule
\end{tabular*}
\end{table}

\begin{table}[t]
\centering
\small
\caption{Sensitivity to the diversity hyperparameters on the validation split. Each block varies one of $K$, $\tau_{\mathrm{div}}$ and $\beta_{\mathrm{div}}$ and holds the other two at the adopted setting, whose value is shown in bold; the adopted row is \textsc{RePT} in every block. The best value in each column within a block is shown in bold.}
\label{tab:hpsens}
\begin{tabular*}{\linewidth}{@{\extracolsep{\fill}}llccccc@{}}
\toprule
Parameter & Value & RMM $\uparrow$ & Kinematic $\uparrow$
& Interactive $\uparrow$ & Map-based $\uparrow$ & minADE $\downarrow$ \\
\midrule
Rollouts per scene $K$
  & 3 & 0.7877 & 0.4879 & 0.8161 & \textbf{0.9225} & 1.281 \\
  & \textbf{4} & \textbf{0.7882} & \textbf{0.4897} & \textbf{0.8171} & 0.9217 & \textbf{1.274} \\
  & 5 & 0.7875 & 0.4885 & 0.8161 & 0.9216 & 1.305 \\
\cmidrule(l{2pt}r{2pt}){1-7}
Clustering threshold $\tau_{\mathrm{div}}$
  & 2.0 & 0.7881 & \textbf{0.4901} & 0.8161 & \textbf{0.9224} & 1.287 \\
  & \textbf{3.0} & \textbf{0.7882} & 0.4897 & \textbf{0.8171} & 0.9217 & \textbf{1.274} \\
  & 4.0 & 0.7875 & 0.4884 & 0.8165 & 0.9211 & 1.301 \\
\cmidrule(l{2pt}r{2pt}){1-7}
Bonus weight $\beta_{\mathrm{div}}$
  & 0.1 & 0.7881 & \textbf{0.4900} & 0.8161 & 0.9225 & \textbf{1.263} \\
  & \textbf{0.2} & \textbf{0.7882} & 0.4897 & \textbf{0.8171} & 0.9217 & 1.274 \\
  & 0.3 & 0.7881 & 0.4889 & 0.8165 & \textbf{0.9226} & 1.298 \\
\bottomrule
\end{tabular*}
\end{table}

\begin{figure}[t]
\centering
\includegraphics[width=\linewidth]{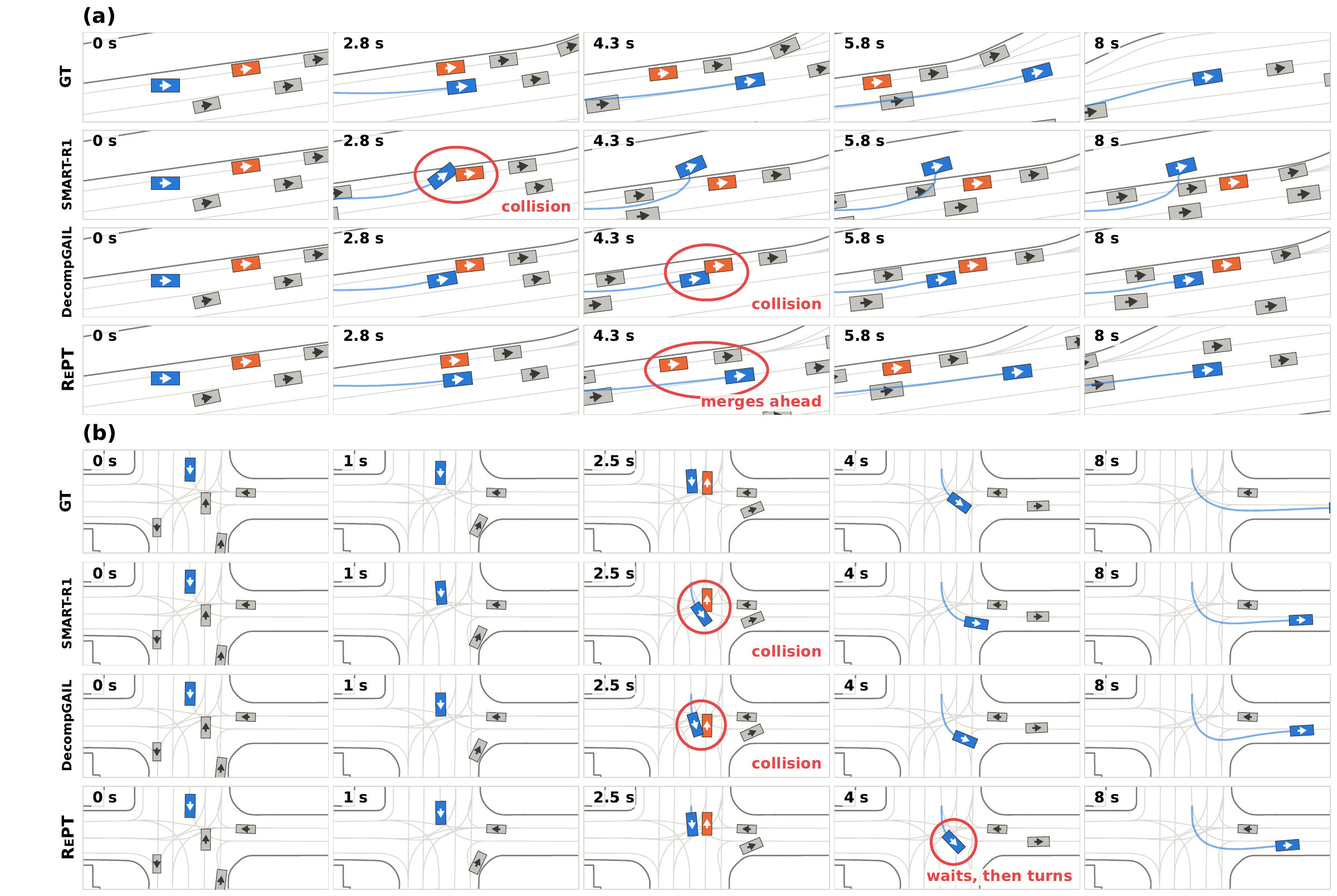}
\caption{The two scenes of \autoref{fig:qualitative} under post-training methods: (a) a dense merge, (b) an unprotected left turn. Rows: logged trajectory (GT), then SMART-R1, DecompGAIL and \textsc{RePT}, one rollout each; columns advance in time. SMART-R1 and DecompGAIL are post-trained from \textsc{Base} on the same TrajTok backbone. Blue is the agent of interest, orange the vehicle it interacts with. Red circles mark the collision in each row that collides and the resolution in the \textsc{RePT} row.}
\label{fig:comparison}
\end{figure}

\paragraph{The gain sits in the collision likelihood.}
All six post-trained configurations exceed \textsc{Base} on collision likelihood, and \textsc{RePT} is the highest of them. Collision likelihood
shares the largest weight among the ten components with offroad likelihood, and it is the component
that most directly measures how agents resolve one another's paths. The
observation that the improvement appears in interaction takes this concrete form
at the component level.

\paragraph{The kinematic components barely move.}
Each of the four varies little across the configurations, and \textsc{RePT} holds at or above \textsc{Base} on linear acceleration, angular speed and angular acceleration. 
What movement there is follows the spread of the rollouts rather than any single agent's motion: adding the diversity bonus raises all four components on both pools, from \textsc{Full} to \textsc{Full+Div} and from \textsc{Hard} to \textsc{RePT}.

\paragraph{The small shift in the distance-based components is the other side of
avoiding collisions.}
Distance to the nearest object and time to collision are likelihoods: they
measure how far the distribution a simulation produces overlaps the distribution
of logged driving, not whether a larger value is safer. A policy that avoids
collisions more reliably keeps wider gaps, and those gaps depart from the logged
distribution. Both move only slightly, and once the weights are applied they
return only part of what the collision term gains.

\paragraph{Map compliance is preserved.}
Offroad likelihood and traffic light likelihood stay within a narrow band for every configuration except \textsc{Easy+Div}, which loses the most offroad likelihood, as its map-based score in \autoref{tab:ablation} already shows. That
the improvement in interaction is not traded against map compliance holds at the
component level as well.

\subsection{Sensitivity to the diversity hyperparameters}
\label{apdx:sensitivity}
The diversity bonus depends on three values: the number of rollouts drawn per
scene $K$, the threshold $\tau_{\mathrm{div}}$ at which two rollouts are placed
in the same cluster, and the weight $\beta_{\mathrm{div}}$ with which the diversity bonus
enters the reward. The three do different work. $K$ sets how many alternatives
the comparison has to draw on, $\tau_{\mathrm{div}}$ decides when two rollouts
count as different, and $\beta_{\mathrm{div}}$ sets how heavily the resulting
diversity weighs against realism. Each is varied on its own with the other two
held at the adopted setting and training run to the same step, so that the three
axes can be read independently. Results are reported in \autoref{tab:hpsens},
and the adopted setting gives the highest RMM on all three axes.


\paragraph{Each axis has an interior optimum.}
RMM falls off when the number of rollouts is raised or lowered, and the same
holds for the clustering threshold and the diversity bonus weight. The diversity bonus is
therefore not a component that improves monotonically with its strength. The two
ends of the threshold make this concrete: one that is too small classifies
almost every rollout as distinct, so the diversity bonus becomes close to a constant, and
one that is too large collects rollouts carrying genuinely different futures
into a single group, so the diversity bonus disappears. In either case the structure of
the group stops reaching the reward, and the purpose of the diversity bonus is defeated.

\paragraph{The number of rollouts is the axis tied to compute.}
With fewer rollouts there are fewer alternatives inside a group, so it is less
clear what a relative advantage is pointing at; with more, the compute spent on
one scene rises and fewer scenes are seen under the same budget. The other two
axes carry no such trade, and the adopted value is the balance between these two
directions.

\paragraph{The diversity bonus weight is the least sensitive.}
Halving it or raising it by half moves the metric less than either of the other
two axes. What matters is that the diversity bonus is present, rather than that its
strength be tuned finely within a narrow range. Removing it altogether, which gives \textsc{Hard}, costs more than any point on this axis.

\paragraph{What the three axes move is the spread of the samples.}
The three group summaries barely change across the nine settings, while minADE
varies visibly. The hyperparameters of the diversity bonus are therefore not
pushing any single realism component directly; they control how far apart the
rollouts drawn for one scene end up. The change in RMM is what follows when that
spread is right.

\subsection{Comparison with post-training methods}
\label{apdx:comparison}

\autoref{fig:comparison} shows the two scenes of \autoref{fig:qualitative} under the two published methods of \autoref{tab:quartile}. SMART-R1~\citep{pei2026advancing} and DecompGAIL~\citep{guo2026decompgail} are post-trained from \textsc{Base}, the TrajTok checkpoint \textsc{RePT} starts from, with the same backbone and their own objectives over the full training set. The rows therefore differ in the objective and in where it is placed, not in the model being post-trained.

In the merge~(a), neither method resolves the interaction, and the two fail in opposite ways. SMART-R1 cuts into the mainline at 2.8\,s, before it has pulled ahead of the mainline vehicle, and collides with it, at the same moment as \textsc{Full} in \autoref{fig:qualitative}. DecompGAIL stays alongside the mainline vehicle, neither yielding nor pulling ahead, and collides at 4.3\,s, as \textsc{Base} does. At the left turn~(b), both begin the turn at 2.5\,s while the oncoming vehicle is still in the intersection and collide with it, the failure of \textsc{Base} and of every configuration except \textsc{RePT} in \autoref{fig:qualitative}. \textsc{RePT} merges ahead in~(a) and waits for the oncoming vehicle before turning in~(b), as the log does.

Two scenes with one rollout per method illustrate the pattern rather than establish it; the pattern itself is in \autoref{tab:quartile}, where both methods leave Q1 below \textsc{Base} and only \textsc{RePT} rises above it. The two objectives differ, one threshold-based and one adversarial, yet both keep the collision that places these scenes in the hardest quartile, as \autoref{sec:difficulty} describes for a reward placed over the full training set.

\subsection{Simpler diversity terms}
\label{apdx:simpler}
All three variants use the hardest-quartile pool, $K = 4$ and 30k steps, and differ from \textsc{RePT} only in the diversity term. \textsc{Hard+Ent} adds the entropy of each agent's next-token distribution, averaged over valid agent-steps, to the objective; its coefficient was chosen from $\{10^{-4}, 10^{-3}, 10^{-2}\}$ by validation RMM ($10^{-3}$). \textsc{Hard+Dist} replaces the cluster-based bonus with the mean distance to the other rollouts of the group, $\bar{d}_k = \frac{1}{K-1}\sum_{j \neq k} d(j,k)$, mapped to the same range as $E_k$,
\begin{equation*}
E^{\mathrm{dist}}_k = 1 + (\sqrt{K} - 1)\left(1 - e^{-\bar{d}_k / \tau_{\mathrm{div}}}\right),
\end{equation*}
with the same distance, realism gate and $\beta_{\mathrm{div}}$ as \textsc{RePT}, so that the two differ only in clustering. \textsc{RePT w/o gate} gives $E_k = \sqrt{K/n_k}$ to every rollout regardless of its realism. Results are in \autoref{tab:ablation} and \autoref{tab:quartile}.

\subsection{Robustness to the backbone and the pool size}
\label{apdx:robust}
\paragraph{Backbone.} We apply \textsc{Full}, \textsc{Hard} and \textsc{RePT} to CAT-K~\citep{zhang2025closed} with the settings used for TrajTok; the difficulty pool and the evaluation quartiles are recomputed from the RMM of the CAT-K checkpoint (\autoref{tab:catk}). The pattern matches TrajTok. \textsc{Full} gains 0.0021 in RMM, mostly on the easiest quartile, and leaves Q1 below \textsc{Base}; \textsc{Hard} does not lift Q1 either; without the bonus both lose kinematic score. \textsc{RePT} gains 0.0060 in RMM, most on Q1 (+0.0081). The gain is larger than on TrajTok, which we attribute to the weaker backbone leaving more room.

\paragraph{Pool size.} We vary the training pool to the lowest 12.5\% and 50\%, keeping the evaluation quartiles fixed (\autoref{tab:pool}); the 100\% row is \textsc{Full+Div}. Every targeted pool lifts Q1 above \textsc{Base} (+0.0022, +0.0017, +0.0003 for 12.5\%, 25\%, 50\%), while the full pool lowers it ($-0.0026$). Narrower pools lift Q1 more and cost more on Q4, and RMM is highest at 25\% and 50\%.

\begin{table}[t]
\centering
\small
\caption{CAT-K backbone on the validation subset. Top: overall metrics. Bottom: RMM by difficulty quartile of the CAT-K checkpoint.}
\label{tab:catk}
\begin{tabular*}{\linewidth}{@{\extracolsep{\fill}}lccccc@{}}
\toprule
Model & RMM $\uparrow$ & Kinematic $\uparrow$ & Interactive $\uparrow$ & Map-based $\uparrow$ & minADE $\downarrow$ \\
\midrule
\textsc{Base} & 0.7810 & 0.4868 & 0.8083 & 0.9139 & \textbf{1.318} \\
\textsc{Full} & 0.7831 & 0.4859 & 0.8125 & 0.9150 & 1.348 \\
\textsc{Hard} & 0.7840 & 0.4860 & 0.8142 & 0.9154 & 1.365 \\
\textsc{RePT} & \textbf{0.7870} & \textbf{0.4888} & \textbf{0.8166} & \textbf{0.9192} & 1.324 \\
\midrule
 & Q1 (hardest) & Q2 & Q3 & Q4 (easiest) & \\
\midrule
\textsc{Base} & 0.7090 & 0.7754 & 0.7993 & 0.8402 & \\
\textsc{Full} & 0.7085 & 0.7774 & 0.8007 & \textbf{0.8460} & \\
\textsc{Hard} & 0.7088 & 0.7799 & 0.8032 & 0.8442 & \\
\textsc{RePT} & \textbf{0.7171} & \textbf{0.7802} & \textbf{0.8052} & 0.8456 & \\
\bottomrule
\end{tabular*}
\end{table}

\begin{table}[t]
\centering
\small
\caption{Training pool size on the validation subset (TrajTok). The 25\% row is \textsc{RePT}; the 100\% row is \textsc{Full+Div}. Top: overall metrics. Bottom: RMM by difficulty quartile.}
\label{tab:pool}
\begin{tabular*}{\linewidth}{@{\extracolsep{\fill}}lccccc@{}}
\toprule
Pool & RMM $\uparrow$ & Kinematic $\uparrow$ & Interactive $\uparrow$ & Map-based $\uparrow$ & minADE $\downarrow$ \\
\midrule
\textsc{Base} & 0.7871 & 0.4890 & 0.8144 & \textbf{0.9225} & \textbf{1.264} \\
Lowest 12.5\% & 0.7872 & 0.4895 & 0.8160 & 0.9203 & 1.286 \\
Lowest 25\% & \textbf{0.7882} & \textbf{0.4897} & \textbf{0.8171} & 0.9217 & 1.274 \\
Lowest 50\% & 0.7880 & 0.4893 & 0.8163 & 0.9223 & 1.279 \\
100\% & 0.7875 & 0.4891 & 0.8157 & 0.9217 & 1.294 \\
\midrule
 & Q1 (hardest) & Q2 & Q3 & Q4 (easiest) & \\
\midrule
\textsc{Base} & 0.7162 & 0.7786 & 0.8054 & 0.8483 & \\
Lowest 12.5\% & \textbf{0.7184} & 0.7803 & 0.8042 & 0.8461 & \\
Lowest 25\% & 0.7179 & 0.7810 & 0.8059 & 0.8481 & \\
Lowest 50\% & 0.7165 & \textbf{0.7812} & 0.8061 & 0.8485 & \\
100\% & 0.7136 & 0.7801 & \textbf{0.8074} & \textbf{0.8488} & \\
\bottomrule
\end{tabular*}
\end{table}

\subsection{Collision rate and diversity on the hardest quartile}
\label{apdx:diversity}
\autoref{tab:div_full} extends \autoref{tab:div_q1} to every model. Models with the bonus keep diversity close to \textsc{Base}, but only \textsc{RePT} substantially lowers the collision rate: keeping several branches alive helps only when the bonus acts on the difficult scenes. \autoref{tab:div_train} tracks the mean number of clusters per training group ($K = 4$) for \textsc{Hard} and \textsc{RePT}, which differ only in the bonus. Under \textsc{Hard} it falls steadily, by about a third over training; under \textsc{RePT} it dips early and recovers, ending slightly above its initial value.

\begin{table}[t]
\centering
\small
\caption{Collision rate and diversity of the 32 rollouts on the hardest quartile for all models.}
\label{tab:div_full}
\begin{tabular*}{\linewidth}{@{\extracolsep{\fill}}lccc@{}}
\toprule
Model & Collision rate $\downarrow$ & Spread $\uparrow$ & \# Clusters $\uparrow$ \\
\midrule
\textsc{Base}       & 25.16\% & 4.03 & 10.35 \\
\textsc{Full}       & 25.56\% & 3.56 & 9.90 \\
\textsc{Full+Div}   & 25.43\% & 3.94 & 10.22 \\
\textsc{Easy+Div}   & 28.50\% & 3.98 & 10.32 \\
\textsc{Random+Div} & 25.31\% & 3.88 & 10.12 \\
\textsc{Hard}       & 25.01\% & 3.31 & 7.83 \\
\textsc{RePT}       & \textbf{19.03\%} & \textbf{4.05} & \textbf{10.42} \\
\midrule
SMART-R1~\citep{pei2026advancing}    & 25.24\% & 3.86 & 10.04 \\
DecompGAIL~\citep{guo2026decompgail} & 24.42\% & 3.93 & 10.15 \\
\bottomrule
\end{tabular*}
\end{table}

\begin{table}[t]
\centering
\small
\caption{Mean number of clusters per training group ($K = 4$) during post-training on the hardest-quartile pool.}
\label{tab:div_train}
\begin{tabular*}{\linewidth}{@{\extracolsep{\fill}}lcccccc@{}}
\toprule
Step & 0 & 6k & 12k & 18k & 24k & 30k \\
\midrule
\textsc{Hard} & 2.47 & 2.25 & 1.92 & 1.84 & 1.73 & 1.68 \\
\textsc{RePT} & 2.47 & 2.41 & 2.35 & 2.39 & 2.47 & 2.51 \\
\bottomrule
\end{tabular*}
\end{table}

\subsection{Vulnerable road users and minADE by difficulty}
\label{apdx:more}
\begin{figure}[t]
\centering
\includegraphics[width=\linewidth]{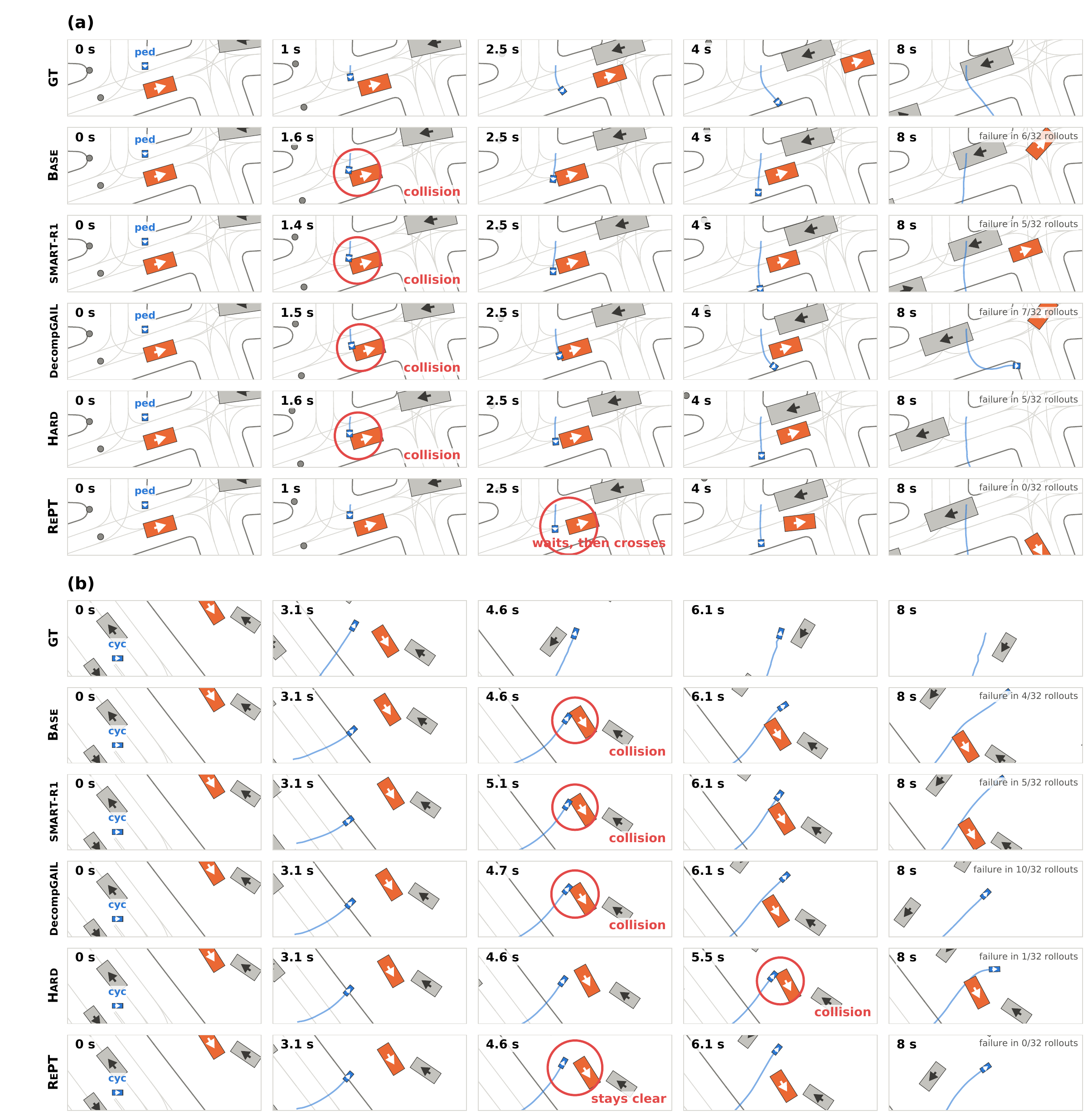}
\caption{Two scenes with vulnerable road users from the hardest quartile: (a) a pedestrian crossing, (b) a cyclist crossing a lane. Rows: GT, then \textsc{Base}, SMART-R1, DecompGAIL, \textsc{Hard} and \textsc{RePT}, one rollout each; blue is the pedestrian or cyclist, orange the vehicle it interacts with. The last column gives the number of the 32 rollouts that collide.}
\label{fig:vru}
\end{figure}

\paragraph{Vulnerable road users.} \autoref{tab:vru} reports RMM computed on pedestrians and cyclists only, with the official evaluation code restricted to agents of each type. \textsc{RePT} improves both the most (+0.0036, +0.0030 over \textsc{Base}). \autoref{fig:vru} shows two such scenes from the hardest quartile; in both, only \textsc{RePT} avoids the collision in all 32 rollouts.

\paragraph{minADE by difficulty.} \autoref{tab:minade_q} splits minADE by the quartiles of \autoref{tab:quartile}. On the hardest quartile \textsc{RePT} has the lowest minADE of all models (1.678, vs.\ 1.679 for \textsc{Base}), and it is below \textsc{Hard} on all four quartiles. Its overall increase comes mostly from the easiest quartile (0.940 to 0.972), and this rise is already present without the bonus: \textsc{Hard}, trained on the same pool, rises more there (0.998).

\begin{table}[t]
\centering
\small
\caption{RMM on pedestrians and cyclists (validation subset).}
\label{tab:vru}
\begin{tabular*}{\linewidth}{@{\extracolsep{\fill}}lcc@{}}
\toprule
Model & Pedestrian $\uparrow$ & Cyclist $\uparrow$ \\
\midrule
\textsc{Base} & 0.7757 & 0.6982 \\
SMART-R1~\citep{pei2026advancing}    & 0.7776 & 0.6988 \\
DecompGAIL~\citep{guo2026decompgail} & 0.7780 & 0.6990 \\
\textsc{RePT} & \textbf{0.7793} & \textbf{0.7012} \\
\bottomrule
\end{tabular*}
\end{table}

\begin{table}[t]
\centering
\small
\caption{minADE by difficulty quartile on the validation subset (lower is better).}
\label{tab:minade_q}
\begin{tabular*}{\linewidth}{@{\extracolsep{\fill}}lcccc@{}}
\toprule
Model & Q1 (hardest) & Q2 & Q3 & Q4 (easiest) \\
\midrule
\textsc{Base}       & 1.679 & 1.362 & 1.076 & 0.940 \\
\textsc{Full}       & 1.696 & 1.370 & 1.086 & 0.953 \\
\textsc{Full+Div}   & 1.709 & 1.379 & 1.094 & 0.995 \\
\textsc{Easy+Div}   & 1.738 & 1.397 & 1.112 & 1.002 \\
\textsc{Random+Div} & 1.735 & 1.406 & 1.126 & 1.005 \\
\textsc{Hard}       & 1.713 & 1.382 & 1.104 & 0.998 \\
\textsc{RePT}       & \textbf{1.678} & 1.365 & 1.081 & 0.972 \\
\midrule
SMART-R1~\citep{pei2026advancing}    & 1.685 & \textbf{1.351} & \textbf{1.042} & \textbf{0.928} \\
DecompGAIL~\citep{guo2026decompgail} & 1.723 & 1.389 & 1.092 & 0.958 \\
\bottomrule
\end{tabular*}
\end{table}

\subsection{Gradient contribution, compute cost and a re-selected pool}
\paragraph{Contribution to the update.}
\label{apdx:grad}
\autoref{fig:gradient} sums per-scene gradient norms, which ignores how gradients within a quartile align or cancel. At the same checkpoint we therefore also compute each quartile's contribution to the summed gradient $G$, $\langle G_q, G\rangle / \lVert G\rVert^2$, where $G_q$ sums the gradients of quartile $q$; the four contributions add to one (\autoref{tab:grad}). The imbalance grows: the easiest quartile contributes 36.2\% and the hardest 17.1\%, since gradients of easy scenes point in similar directions and add up, while those of difficult scenes partly cancel.

\paragraph{Compute cost.}
\label{apdx:cost}
During training each scene is rolled out $K = 4$ times and each rollout is scored on its own; 32 rollouts are used only to select the pool once before training and for evaluation (\autoref{tab:cost}). At the same number of steps \textsc{RePT} takes about 6\% longer than \textsc{Full}, the cost of the distances and clustering among the four rollouts.

\paragraph{Re-selecting the pool.}
\label{apdx:rolling}
We also re-select the lowest 25\% with the current policy every 10k steps (twice during training). The re-selected pool matches the fixed one on Q2--Q4 but does not lift Q1, which stays at the level of \textsc{Base} (\autoref{tab:rolling}). In this setting, the fixed pool thus worked better on Q1, in addition to keeping the gain attributable to where the reward is placed. One possible reason is that a re-selected pool can drop a scene before the bonus has found a resolution for it.

\begin{table}[t]
\centering
\small
\caption{Share of the summed per-scene gradient norm (\autoref{fig:gradient}) and contribution to the summed gradient, by difficulty quartile, at the supervised checkpoint.}
\label{tab:grad}
\begin{tabular*}{\linewidth}{@{\extracolsep{\fill}}lcc@{}}
\toprule
Quartile & Share of $\sum \lVert g \rVert$ & Contribution to the update \\
\midrule
Q1 (hardest) & 21.6\% & 17.1\% \\
Q2 & 23.5\% & 21.9\% \\
Q3 & 23.3\% & 24.9\% \\
Q4 (easiest) & 31.6\% & 36.2\% \\
\bottomrule
\end{tabular*}
\end{table}

\begin{table}[t]
\centering
\small
\caption{Compute cost on eight NVIDIA B200 GPUs.}
\label{tab:cost}
\begin{tabular*}{\linewidth}{@{\extracolsep{\fill}}lc@{}}
\toprule
Stage & Cost \\
\midrule
Pool selection (once, shared by all configurations) & 120 GPU-hours (15 h) \\
\textsc{Full} post-training (30k steps) & 248 GPU-hours (31 h) \\
\textsc{RePT} post-training (30k steps) & 264 GPU-hours (33 h) \\
\bottomrule
\end{tabular*}
\end{table}

\begin{table}[t]
\centering
\small
\caption{Fixed versus re-selected (every 10k steps) hardest-quartile pool on the validation subset.}
\label{tab:rolling}
\begin{tabular*}{\linewidth}{@{\extracolsep{\fill}}lccccc@{}}
\toprule
Pool & RMM $\uparrow$ & Kinematic $\uparrow$ & Interactive $\uparrow$ & Map-based $\uparrow$ & minADE $\downarrow$ \\
\midrule
Fixed (\textsc{RePT}) & \textbf{0.7882} & \textbf{0.4897} & \textbf{0.8171} & \textbf{0.9217} & \textbf{1.274} \\
Re-selected & 0.7877 & 0.4895 & 0.8165 & 0.9212 & 1.283 \\
\midrule
 & Q1 (hardest) & Q2 & Q3 & Q4 (easiest) & \\
\midrule
Fixed (\textsc{RePT}) & \textbf{0.7179} & \textbf{0.7810} & \textbf{0.8059} & \textbf{0.8481} & \\
Re-selected & 0.7162 & 0.7808 & 0.8058 & 0.8480 & \\
\bottomrule
\end{tabular*}
\end{table}

\subsection{Value-based advantage}
\label{apdx:ppo}
We also replace the group-relative advantage with PPO, which estimates the advantage with a learned value function, and train it from \textsc{Base} with the same RMM reward on the full pool and on the hardest-quartile pool (\autoref{tab:ppo}). Both runs leave Q1 below \textsc{Base} (0.7138 and 0.7142 vs.\ 0.7162) and fall slightly below it on the other quartiles as well, consistent with the drop below the supervised model that \citet{pei2026advancing} report for PPO and attribute to a value function that is hard to train. As with \textsc{Hard}, aiming the reward at the hardest quartile does not lift Q1 without the bonus: how the advantage is estimated does not change where the gain falls.

\begin{table}[t]
\centering
\small
\caption{RMM by difficulty quartile with a value-based advantage (PPO) on the validation subset. \textsc{Hard} and \textsc{RePT} are repeated from \autoref{tab:quartile}.}
\label{tab:ppo}
\begin{tabular*}{\linewidth}{@{\extracolsep{\fill}}lcccc@{}}
\toprule
Model & Q1 (hardest) & Q2 & Q3 & Q4 (easiest) \\
\midrule
\textsc{Base} & 0.7162 & 0.7786 & 0.8054 & \textbf{0.8483} \\
PPO, full pool & 0.7138 & 0.7779 & 0.8049 & 0.8479 \\
PPO, hardest-quartile pool & 0.7142 & 0.7784 & 0.8051 & 0.8475 \\
\textsc{Hard} & 0.7149 & 0.7809 & \textbf{0.8059} & 0.8474 \\
\textsc{RePT} & \textbf{0.7179} & \textbf{0.7810} & \textbf{0.8059} & 0.8481 \\
\bottomrule
\end{tabular*}
\end{table}

\end{document}